\documentclass[letterpaper,10pt,conference]{ieeeconf}

\usepackage{amsmath,amssymb,amsfonts}
\usepackage{graphicx}
\usepackage{booktabs,tabularx,array}
\usepackage{subcaption}
\usepackage{cite}
\usepackage{flushend}
\usepackage{float}
\usepackage[hidelinks]{hyperref}
\hypersetup{
    pdftitle={Teleoperate What You See through Everyday Screens for Robot Manipulators},
    pdfauthor={Yi Wang, Yuchen Yang, Yijun Lu, Gentiane Venture}
}

\IEEEoverridecommandlockouts
\title{\LARGE \bf
Teleoperate What You See through Everyday Screens for Robot Manipulators
}

\author{Yi Wang$^{1}$, Yuchen Yang$^{2}$, Yijun Lu$^{2}$,
and Gentiane Venture$^{1}$%
\thanks{$^{1}$Yi Wang and Gentiane Venture are with the
Graduate School of Engineering, The University of Tokyo, Japan.
{\tt\small \{yiw1022,venture\}@g.ecc.u-tokyo.ac.jp}}%
\thanks{$^{2}$Yuchen Yang and Yijun Lu are with
Waseda University, Japan.
{\tt\small yangyuchen@fuji.waseda.jp},
{\tt\small yijun@ruri.waseda.jp}}%
}

\begin{document}

\maketitle
\thispagestyle{empty}
\pagestyle{empty}

\begin{abstract}
Human teleoperation is widely used to collect demonstrations for robot learning,
but many existing systems rely on specialized input hardware, such as an extra
leader arm or VR controllers.
This increases the cost and setup complexity of data collection and limits
participation by non-expert users.
In this paper, we present
a view-aligned teleoperation framework that enables 6-DoF end-effector control
using everyday devices, including computers and smartphones.
Given fixed and calibrated cameras, we design an interface that allows users to
specify end-effector motion directly in the live camera view through mouse or
touch dragging, with dedicated depth and orientation controls. We evaluate both interfaces against VR and physical leader-arm controllers in a
user study with 12 participants across 5 real-world manipulation tasks.
The PC and smartphone interfaces resulted in only 5 and 7 failed attempts,
compared with 11 for VR and 21 for the leader arm, while also achieving
significantly higher ease-of-learning ratings and lower physical fatigue. In addition, the smartphone
interface also stand out in perceived
predictability of robot–environment interaction.
Both interfaces also
yield lower jerk scores for PC and smartphone (8.05 and 1.89) than for VR and the leader arm
(51.65 and 29.21), demonstrating the effectiveness of everyday-device
teleoperation for accessible and smooth demonstration collection.

\end{abstract}

\section{INTRODUCTION}

\label{sec:introduction}

Data-driven robot learning has enabled manipulators to acquire increasingly
complex skills from human demonstrations
\cite{schaal1999imitation,argall2009survey,zhang2018deep}. Recent large-scale robot learning systems further show that increasing the scale and diversity of demonstration data can substantially improve policy
performance and generalization
\cite{brohan2022rt1,brohan2023rt2,walke2023bridgedata,khazatsky2024droid,openx2024}.
Beyond dataset scale, the quality and behavioral coverage of human
demonstrations also have a substantial impact on downstream policy learning
\cite{mandlekar2022robomimic}.
As robot-learning datasets continue to grow, efficient and broadly deployable demonstration collection has therefore become an increasingly important
component of the learning pipeline
\cite{khazatsky2024droid}.
However, collecting robot demonstrations remains considerably more costly
than acquiring image or language data because each trajectory requires interaction with a physical robot together with synchronized observations,
robot states, and actions \cite{khazatsky2024droid}.
Teleoperation therefore plays a central role in determining not only how efficiently robot data can be collected, but also the consistency, diversity,
and downstream utility of the resulting demonstrations
\cite{mandlekar2022robomimic}.

Existing teleoperation approaches provide different trade-offs between
control fidelity, hardware requirements, and accessibility.
Leader--follower systems such as ALOHA and GELLO provide direct and
expressive control through mechanically matched devices, but require
additional articulated hardware
\cite{zhao2023aloha,wu2024gello}.
VR and mixed-reality interfaces offer spatially intuitive control, yet
typically depend on dedicated controllers, headsets, or tracking systems
\cite{zhang2018deep,rakita2017motion,arunachalam2023holodex,iyer2025openteach}.
Other low-cost interfaces, such as 3D input devices, reduce system complexity but are relatively expensive and not widely used in everyday settings
\cite{gliesche2020keyboard, mandlekar2018roboturk}.
Vision-based systems instead infer human hand or body motion and retarget it
to the robot
\cite{handa2020dexpilot,qin2023anyteleop},
but remain sensitive to pose-estimation errors, occlusion, and
human--robot morphology differences.
Remote and crowdsourced systems further demonstrate the value of lowering
the barrier to teleoperation for scalable data collection
\cite{mandlekar2022robomimic}.

\begin{figure}
    \noindent
    \centering
    \includegraphics[width=0.95\linewidth]{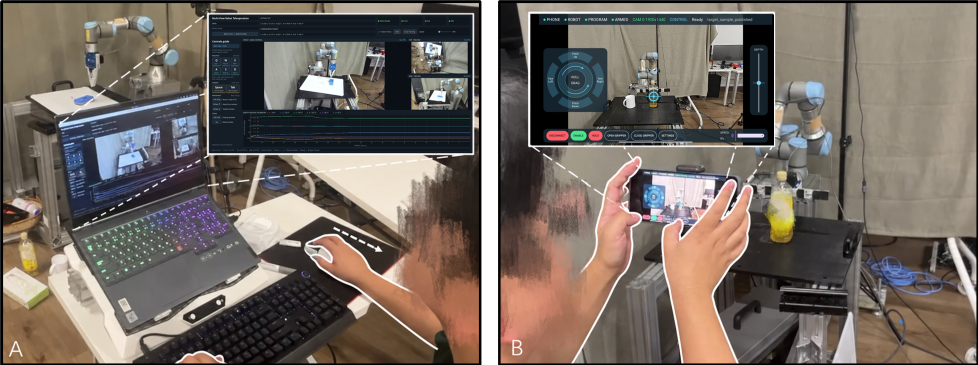}
    \caption{We show our teleoperation system with UR3 robot.
        (A) Computer interface.
        (B) Smartphone interface.The enlarged insets show the corresponding
        user interfaces.}
    \label{fig:overview_both_system}
\end{figure}

Computers and smartphones provide an appealing alternative because they are
ubiquitous, familiar, and already integrate visual feedback with interactive
input.
However, conventional mouse and touchscreen interaction is inherently
two-dimensional, whereas robotic manipulation requires control of a
six-degree-of-freedom end-effector pose.
Existing touchscreen approaches can simplify interaction for constrained manipulation tasks \cite{cardenas2026touchscreen}, while pose-tracked smartphones can support robot teleoperation through device motion \cite{mandlekar2018roboturk}. Nevertheless, providing full-pose control while allowing users to intuitively perceive the robot’s interaction with objects in the environment, without additional spatial tracking remains challenging.
The key difficulty is therefore to map screen-space intent into 3D robot
motion while maintaining a predictable visual correspondence between user
input and end-effector behavior.
Moreover, because human input may change faster than a physical manipulator
can execute commands, the interface must allow users to revise their intent
without waiting for obsolete motion commands to complete.

To address these challenges, we introduce a teleoperation framework which turns the live robot camera view
into an interactive control surface for 6DoF manipulation, using either a
computer or a smartphone.
As shown in Fig. \ref{fig:overview_both_system}, the system combines image-plane interaction with explicit depth and
orientation control, and maps these inputs to Cartesian end-effector targets
through calibrated camera geometry.
An interruptible reference-generation mechanism further enables obsolete
pending commands to be replaced when the operator changes intent while
maintaining smooth robot motion.
We evaluate our system from both human-operation and
robot-learning perspectives using 12 participants across
5 manipulation tasks, comparing our teleoperation system with VR controller and physical leader-follower interface in terms of subjective and objective metrics.
Overall, our system achieves fewer failed attempts and lower mean trajectory jerk, with higher ease-of-learning ratings and lower self-reported physical fatigue than the tested VR and leader-arm interfaces. It also receives high ratings for environment interaction intuitiveness.

Our main contributions can be summarized as follows:
\begin{itemize}
    \item
    We present a view-aligned framework for
    6D pose robot teleoperation using daily tools including computers and smartphones,
    without specialized teleoperation controllers.

    \item
    We achieve an interaction that combines direct end-effector
control in the camera view with dedicated depth and orientation
controls, enabling intuitive robot--environment interaction and making teleoperation easier to learn and more relaxed physically.

    \item We evaluate the framework through a user study, characterizing both
    subjective user experience,
and the smoothness of the collected demonstration trajectories.
\end{itemize}

\section{RELATED WORK}

\subsection{Teleoperation for Robot Manipulation}
\label{sec:related_teleoperation}

Teleoperation interfaces for manipulation differ in how operator inputs
are mapped to robot motion and in the hardware required to establish this
mapping. Kinematically matched leader arms provide a direct correspondence
between the operator's input and the robot's joint
configuration~\cite{zhao2023aloha,wu2024gello}. This correspondence allows the operator to control the arm's posture
rather than specifying only an end-effector target. Low-cost servo
components and 3D-printed structures reduce the expense of
constructing such a controller. However, their deployment still requires additional articulated
hardware.

Other interfaces can map operator inputs to robot motion without
requiring a kinematically matched leader arm, including keyboards and mice~\cite{gliesche2020keyboard}, joysticks and
3D mice~\cite{cardenas2026touchscreen,wu2024gello},
VR and mixed-reality interfaces~\cite{zhang2018deep,rakita2017motion,
arunachalam2023holodex,iyer2025openteach}, camera-based hand
tracking~\cite{handa2020dexpilot,qin2023anyteleop}, and pose-tracked
smartphones~\cite{mandlekar2018roboturk}. Rather than establishing a
direct joint-to-joint correspondence with the robot, these interfaces
generally map button presses, controller movements, or tracked human
motion to end-effector commands~\cite{wu2024gello}.

Using familiar devices such as computers and smartphones for teleoperation
can reduce the hardware burden and make robot control more accessible to users without robotics expertise. Image-based touchscreen interfaces
allow users to specify robot motion directly on the displayed camera
image. Task-specific designs can simplify this interaction by limiting
the degrees of freedom under direct user control. For surface-contact
manipulation, finger movements specify the two tangential motion
components, while the robot controller regulates normal contact force
and aligns the tool with the surface~\cite{cardenas2026touchscreen}. However, it is not suitable to full end-effector pose control. In contrast, our
interface combines visual interaction with depth and
orientation controls, enabling six-degree-of-freedom manipulation
through a mouse-and-keyboard interface or a smartphone touchscreen. In conclusion, Table~\ref{tab:teleop_interfaces} compares representative teleoperation
interfaces in terms of their input mappings, control capabilities,
and hardware requirements.

\begin{table}[t]
    \centering
    \caption{Comparison of representative teleoperation interfaces.}
    \label{tab:teleop_interfaces}
    \scriptsize
    \setlength{\tabcolsep}{2.2pt}
    \renewcommand{\arraystretch}{1.08}

    \begin{tabularx}{\columnwidth}{@{}
        >{\raggedright\arraybackslash}p{0.21\columnwidth}
        >{\raggedright\arraybackslash}p{0.30\columnwidth}
        >{\raggedright\arraybackslash}X@{}}
        \toprule
        \textbf{Modality} &
        \textbf{Representative methods} &
        \textbf{Characteristics} \\
        \midrule

        Leader--follower &
        ALOHA~\cite{zhao2023aloha};
        GELLO~\cite{wu2024gello} &
        Direct motion mapping; requires a physical leader device. \\
        \addlinespace[1pt]

        Key/axis-based &
        Keyboard/mouse~\cite{gliesche2020keyboard};
        joystick/3D mouse~\cite{cardenas2026touchscreen,wu2024gello} &
        Maps key or axis inputs to end-effector commands. \\
        \addlinespace[1pt]

        Motion-tracked &
        VR/MR~\cite{zhang2018deep,arunachalam2023holodex};
        hand tracking~\cite{qin2023anyteleop};
        smartphone~\cite{mandlekar2018roboturk} &
        Requires pose tracking and motion retargeting. \\
        \addlinespace[1pt]

        Task-specific touch &
        Touchscreen control~\cite{cardenas2026touchscreen} &
        Image-plane control; limited to task-specific motion. \\
        \addlinespace[1pt]

        \textbf{Our interface} &
        \textbf{Mouse/keyboard;
        smartphone touchscreen} &
        \textbf{View-aligned 6-DoF control; no operator/device
        pose tracking.} \\

        \bottomrule
    \end{tabularx}
\end{table}

\subsection{Demonstration Collection for Robot Learning}

Learning from demonstration enables robots to acquire manipulation
skills from human-provided examples~\cite{schaal1999imitation,
argall2009survey}. Teleoperated demonstrations provide supervision
for visuomotor policies~\cite{zhang2018deep,zhao2023aloha,
chi2023diffusionpolicy} and large-scale, multi-task robot
learning~\cite{brohan2022rt1,brohan2023rt2}. However, the usefulness of these demonstrations depends not only on
their quantity but also on their quality and the range of behaviors
they cover~\cite{mandlekar2022robomimic,walke2023bridgedata}.
Demonstration collection therefore remains an important part of the
learning system.

Efforts to expand robot training data include collection across diverse
tasks and environments~\cite{walke2023bridgedata,khazatsky2024droid}
and aggregation across robotic embodiments~\cite{openx2024}. To expand the range and teleoperation accessibility, remote and crowdsourced teleoperation allow geographically distributed
operators to contribute demonstrations without being physically
co-located with the robot~\cite{mandlekar2018roboturk,mandlekar2019roboturk},
while low-cost leader-follower systems reduce the hardware expense of
building demonstration stations~\cite{zhao2023aloha,wu2024gello}. These approaches address different sources of collection cost,
including robot access, operator participation, and input hardware.

An alternative is to collect demonstrations with handheld grippers
without operating a robot during recording~\cite{chi2024umi}. It supports data collection outside robot-equipped environments,
but requires an appropriate correspondence between the recorded
trajectories and the robot's observations and actions at deployment. In contrast, teleoperation retains robot execution during collection,
allowing the demonstrator to observe and correct the robot's actual
behavior. Our work focuses on making this interaction accessible through
everyday input devices, complementing advances in learning algorithms
and large-scale datasets.

\begin{figure*}[t]
    \centering
    \includegraphics[width=0.92\textwidth]{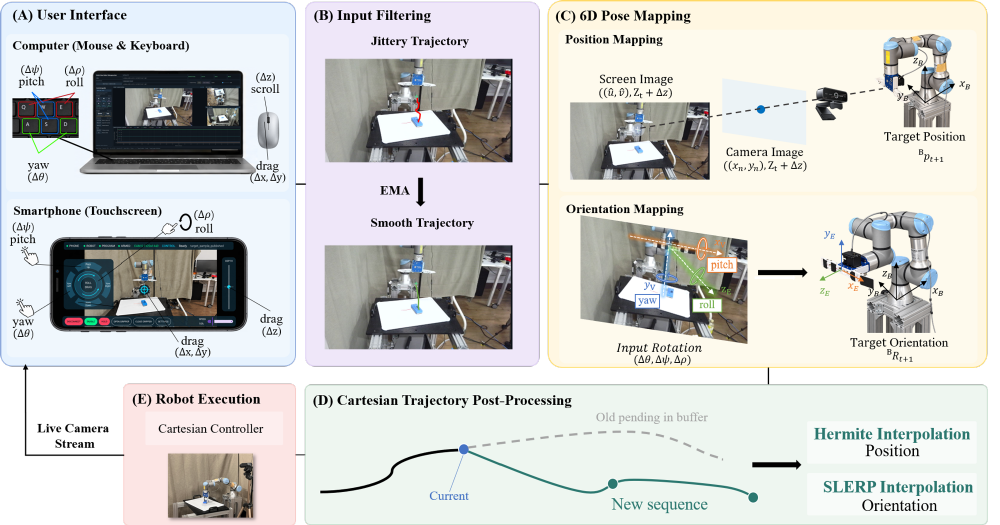}
    \caption{
    Overview of the proposed view-aligned teleoperation framework.
    }
    \label{fig:method}
\end{figure*}

\section{EVERYDAY-DEVICE TELEOPERATION FRAMEWORK}

Our teleoperation system is a camera-mediated teleoperation framework that enables
users to control a robot manipulator using daily computing devices,
including a computer and a smartphone. The central objective is
to retain complete Cartesian control of the robot end effector without
requiring a dedicated motion-tracking system, a kinematically matched leader
arm, or a specialized 6DoF input device.

In our system, users specify motion based on the image, optical depth, and
orientation through separate controls. A calibrated geometric mapping
converts these inputs into complete Cartesian target poses.

\subsection{User Interfaces}
\label{sec:interfaces}
Both interfaces separate translation in the image plane from motion
along the camera optical axis. It allows users to specify
three dimensional translation through two dimensional visual feedback,
while dedicated controls adjust orientation and gripper state.

\paragraph{Computer interface}
As shown in Figure \ref{fig:method}, the computer interface presents 3 fix camera views  for interaction, where we choose the front view, together with top and side views that provide additional spatial
context. Mouse dragging in the front view specifies the end-effector
position in the image plane. Scrolling adjusts depth along the optical axis. Besides, the orientation are controlled by keyboards.

\paragraph{Smartphone interface}
The smartphone is mounted to a holder and displays a local preview from
its rear camera. To control translation based on the image plane, the user can drag the projected end-effector crosshair across the preview. A slider on the
right controls depth along the camera optical axis. Orientation is controlled through two concentric rings on the left.
Dragging around the inner ring specifies the roll about
the end effector's approach axis. The upper and lower sectors of the outer ring control pitch and yaw.

Independent touch pointers allow translation and orientation to be
controlled simultaneously. For our system, gripper opening and closing are issued
separately from Cartesian pose commands by individual buttons.

\subsection{Input Filtering}
\label{sec:Pixel-Space Input Filtering}

Directly converting every pointer or touchscreen event into a Cartesian
target can transfer high-frequency input noise to the
robot. Therefore, before the projection from screen input to 6D pose, we filter the pixel trajectory. First, movements of no more than 2 pixels relative to the previous position are ignored, as they are likely caused by hand tremor or touchscreen noise. Let $\mathbf{u_t}=(u_t,v_t)^\top$ denote the current raw
input pixel, and $\hat{\mathbf{u_t}}=(\hat{u_t},\hat{v_t})^\top$ denote the
filtered control pixel. For larger movements, the filtered coordinate is updated using an exponential moving average:

\begin{equation}
    \hat{\mathbf{u}}_{t}
    =
    \hat{\mathbf{u}}_{t-1}
    +
    \alpha
    \left(
        \mathbf{u}_{t}
        -
        \hat{\mathbf{u}}_{t-1}
    \right),
\end{equation}
where $\mathbf{u}_{t}$ is the current raw pixel coordinate,
$\hat{\mathbf{u}}_{t}$ is the filtered coordinate, and $\alpha$ controls
the trade-off between responsiveness and smoothing.

\subsection{6D Pose Mapping}
\label{sec:camera_mapping}

Let $B$ denote the robot base frame, $E$ the end-effector frame, and $C$ the interactive camera's frame. The camera frame is defined with its \(x\)- and \(y\)-axes pointing image-right and image-down, respectively, and its \(z\)-axis aligned with the optical axis and pointing into the scene. We also define the camera intrinsic matrix $K$, distortion parameters
$\mathbf{d}$, and a fixed camera-to-base transformation
${}^{B}T_C$, with rotation ${}^{B}R_C$ and translation
${}^{B}\mathbf{t}_C$.

\paragraph{Position Mapping}
Display input coordinates are first converted into calibrated source-image
coordinates. Undistortion gives the corresponding
normalized optical coordinates:
\begin{equation}
    (x_n,y_n)
    =
    \operatorname{undistort}
    (\hat{\mathbf{u}};K,\mathbf{d}).
    \label{eq:pixel_undistortion}
\end{equation}

Let ${}^{B}\mathbf{p}_t$ denote the target end-effector position
at time step $t$, expressed in the robot base frame. The current target position ${}^{B}\mathbf{p}_t$ determines its current optical
depth:
\begin{equation}
    {}^{C}\mathbf{p}_t
    =
    ({}^{B}R_C)^\top
    \left(
        {}^{B}\mathbf{p}_t-{}^{B}\mathbf{t}_C
    \right),
    \qquad
    Z_t=\mathbf{e}_z^\top{}^{C}\mathbf{p}_t,
    \label{eq:target_depth}
\end{equation}
where $\mathbf{e}_z=(0,0,1)^\top$.
A camera image-plane input selects a point on the corresponding camera ray
at this depth:
\begin{equation}
    {}^{B}\mathbf{p}^{*}
    =
    {}^{B}R_C
    \left(
        Z_t
        \begin{bmatrix}
            x_n \\ y_n \\ 1
        \end{bmatrix}
    \right)
    +
    {}^{B}\mathbf{t}_C.
    \label{eq:screen_to_base}
\end{equation}
The target orientation remains unchanged during this update.

Depth input instead translates the target along the camera optical
axis:
\begin{equation}
    {}^{B}\mathbf{p}'_t
    =
    {}^{B}\mathbf{p}_t
    +
    {}^{B}R_C\mathbf{e}_z\,\Delta z.
    \label{eq:depth_update}
\end{equation}
The initial target pose ${}^{B}\mathbf{p}_t$ is obtained from robot feedback itself, and subsequent depth changes are specified by the user. Thus, the mapping does not require automatic scene-depth estimation.

\paragraph{Orientation mapping}
Let ${}^{B}R_{E,t}$ denote the target end-effector
orientation at time step $t$.
The local $z$-axis of the end-effector frame is defined
to align with its approach direction.
We use $\operatorname{Rot}_a(\phi)$ to denote an elementary
rotation by angle $\phi$ about coordinate axis
$a\in\{x,y,z\}$, following the right-hand rule. We define a viewing frame $V$ whose $x$-, $y$-, and
$z$-axes point screen-right, screen-up, and toward the
observer, respectively.
For an unmirrored image displayed with a clockwise
rotation $\gamma$ relative to the calibrated source image,
its orientation in the robot base frame is
\begin{equation}
    {}^{B}R_V
    =
    {}^{B}R_C
    \operatorname{Rot}_z(-\gamma)
    \operatorname{diag}(1,-1,-1).
    \label{eq:view_frame}
\end{equation}
The diagonal factor accounts for the axis-direction
differences between the camera and viewing frames.
The viewing frame remains fixed for a given camera pose
and display orientation.

To help users select rotation directions relative to
the displayed scene without mentally tracking the
end-effector's changing local axes or relating them to the
robot base frame, we define pitch and yaw as rotations
about the viewing frame's fixed horizontal axis $x_V$
and vertical axis $y_V$, respectively.
Roll is instead defined about the end-effector's local
approach axis $z_E$, allowing users to adjust its
rotational alignment about this axis.
These names refer to incremental interface controls,
rather than Euler angles of the absolute end-effector
orientation.

Given pitch, yaw, and roll increments
$\Delta\theta$, $\Delta\psi$, and $\Delta\rho$,
respectively, we define
\begin{equation}
    \begin{aligned}
        \Delta R_{\mathrm{view}}
        &=
        \operatorname{Rot}_y(\Delta\psi)
        \operatorname{Rot}_x(\Delta\theta), \\
        \Delta R_{\mathrm{roll}}
        &=
        \operatorname{Rot}_z(\Delta\rho),
    \end{aligned}
    \label{eq:orientation_increments}
\end{equation}
where $\Delta R_{\mathrm{view}}$ is expressed in the
viewing frame and $\Delta R_{\mathrm{roll}}$ is expressed
in the end-effector frame.
When both pitch and yaw increments are nonzero, the
specified product applies pitch first and then yaw
about the fixed viewing axes.

The smartphone orientation target is updated as
\begin{equation}
    \begin{aligned}
        {}^{B}R_{E,t+1}
        ={}&
        {}^{B}R_V
        \Delta R_{\mathrm{view}}
        ({}^{B}R_V)^\top \\
        &\cdot
        {}^{B}R_{E,t}
        \Delta R_{\mathrm{roll}}.
    \end{aligned}
    \label{eq:phone_orientation}
\end{equation}

\subsection{Cartesian Trajectory Post-Processing}
\label{sec:reference_generation}

Inputs from the PC and smartphone interfaces can change rapidly,
whereas the robot's motion is constrained by velocity limits.
We therefore buffer the incoming Cartesian pose samples and
interpolate them to generate references at the control frequency.

Within each input sequence, cubic Hermite interpolation preserves
position and velocity continuity across adjacent segments. To preserve the unit-quaternion constraint and follow the shortest rotational path between sampled orientations, orientation is interpolated using shortest-path SLERP.

When a new input sequence arrives, we discard all unexecuted samples from the previous sequence and start the replacement trajectory from the latest published pose, or the measured end-effector pose if no reference is active.

\section{EXPERIMENTS AND RESULTS}

We carried out two forms of evaluation to demonstrate the accessibility and effectiveness of our teleoperation system for manipulation tasks. Below, we outline our experiment setup and discuss our user study and trajectory analysis.

\begin{figure*}[t]
    \centering
    \includegraphics[width=\textwidth]{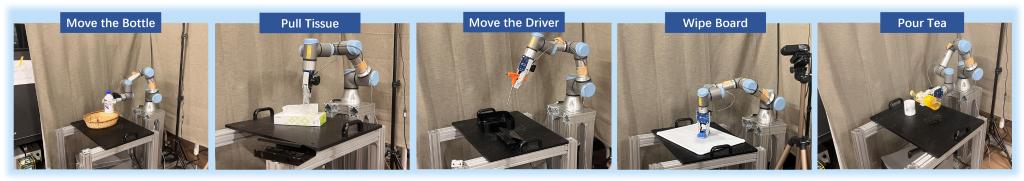}
    \caption{Five manipulation tasks for our experiment.}
    \label{fig:tasks}
\end{figure*}

\begin{figure*}[t]
    \centering

    \begin{subfigure}[t]{0.31\textwidth}
        \centering
        \includegraphics[width=\linewidth]{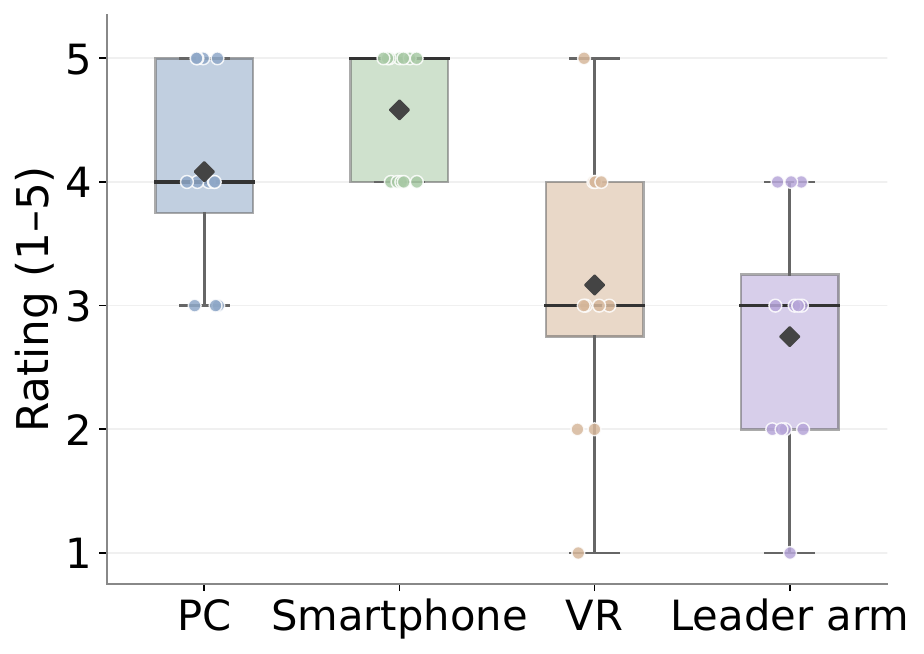}
        \caption{Ease of Learning}
        \label{fig:q1_rating}
    \end{subfigure}
    \hfill
    \begin{subfigure}[t]{0.31\textwidth}
        \centering
        \includegraphics[width=\linewidth]{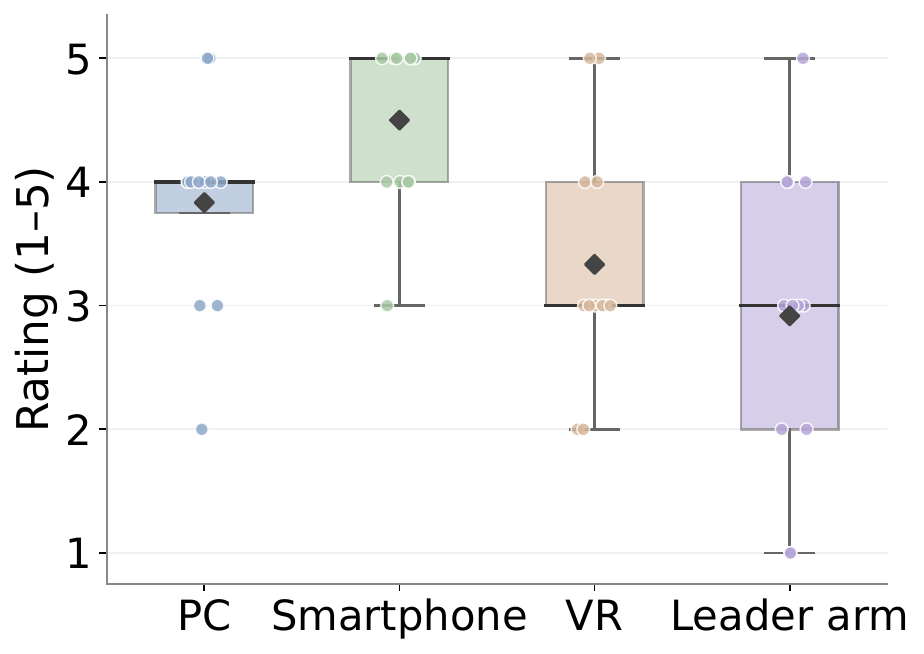}
        \caption{Interaction Predictability}
        \label{fig:q5_rating}
    \end{subfigure}
    \hfill
    \begin{subfigure}[t]{0.31\textwidth}
        \centering
        \includegraphics[width=\linewidth]{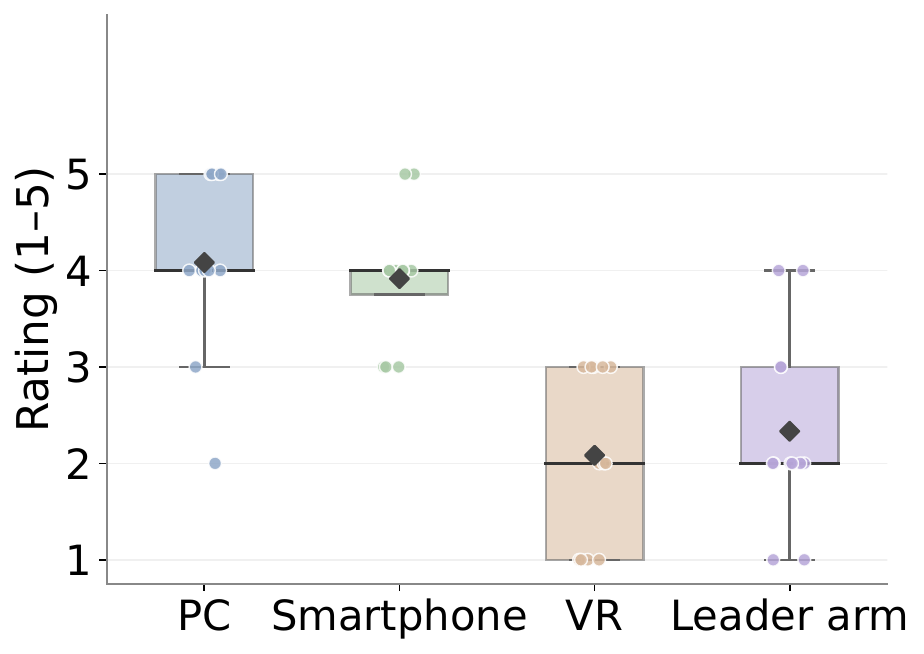}
        \caption{Physical Fatigue}
        \label{fig:q7_rating}
    \end{subfigure}

    \caption{
    Hypothesis related results. Boxes indicate the interquartile range,
horizontal lines indicate the median, diamonds indicate the mean,
and dots represent individual participant ratings. Higher ratings
indicate more favorable responses.
    }
    \label{fig:primary_user_study_ratings}
\end{figure*}

\subsection{Setup}
    Our system used a 6-DOF UR3 as the manipulation robot, equipped with a SAKE Robotics EZGripper. EMEET SmartCam C960 2K is used for visual sensing in different views. We compare our system with a VR controller and a physical leader-arm controller. We use the right-hand controller of an HTC Vive system for VR teleoperation. For leader–follower teleoperation, an SO-101 Leader arm is used as the input device, since we want to compare teleoperation interfaces at the end-effector
pose control level. We evaluate five manipulation tasks, shown in Fig\ref{fig:tasks}, which cover a wide range of different challenges.

\subsection{User Study}
Our hypotheses predicted that \textbf{H.1 (Ease of Learning):} our teleoperation system is perceived as easier to learn than the other teleoperation systems; \textbf{H.2 (Interaction Predictability)} our system provides a more intuitive understanding of robot–environment interaction; and \textbf{H.3 (Physical Demand)} our system imposes lower physical demands on users, with less physical fatigue during teleoperation compared with conventional interfaces.

We recruited 12 volunteers (5 female and 7 male, aged 19--29). None of the participants had received professional training in robot teleoperation. We collected both objective and subjective measures during the user study. For the objective evaluation, we recorded the number of failed attempts before successful task completion. A failed attempt was defined as a trial in which the experimental environment had to be reset, or the participant requested to restart the task. For the subjective evaluation, participants completed a questionnaire shown in Appendix after using each interface to report their perceived experience with the different teleoperation methods.

Participants first practiced each teleoperation method until they were confident to perform the study tasks. They then completed five manipulation tasks under each of the four teleoperation methods. The order of the four methods was randomized for each participant. After each modality, participants filled out a questionnaire evaluating their user experience. After completing all modalities, participants ranked the four teleoperation methods according to their overall preference and provided comments for their experiences.

\subsection{Results}
In this subsection, we first present the results of the user study, and provide a case analysis of the collected data.

\textbf{Task Completion Performance.} Table~\ref{tab:task_success} summarizes the failed attempts
before successful task completion and the pooled success rates across the 4 teleoperation
system. And there are 2 users give up Task 5 in leader-arm controller part after some attempts. The PC interface supported task completion
with the fewest retries in this study.

\begin{table}[H]
    \centering
    \caption{Task failure times before success.}
    \label{tab:task_success}
    \scriptsize
    \setlength{\tabcolsep}{2.3pt}
    \renewcommand{\arraystretch}{1.12}

    \begin{tabular}{lcccccc}
        \toprule
        \textbf{Interface} &
        \shortstack{\textbf{Move}\\\textbf{bottle}} &
        \shortstack{\textbf{Pull}\\\textbf{tissue}} &
        \shortstack{\textbf{Move}\\\textbf{driver}} &
        \shortstack{\textbf{Wipe}\\\textbf{board}} &
        \shortstack{\textbf{Pour}\\\textbf{tea}} &
        \shortstack{\textbf{Total}\\\textbf{fail}}  \\      \midrule

        PC          & 3 & 1 & 1 & 0 & 0 & 5 \\
        Smartphone  & 0 & 0 & 4 & 3 & 0 & 7 \\
        VR          & 3 & 1 & 5 & 2 & 0 & 11 \\
        Leader arm  & 2 & 5 & 1 & 5 & 8 & 21 \\

        \bottomrule
    \end{tabular}
\end{table}

It reported by users that the PC interface’s additional camera views and precise mouse input supported depth perception and fine positioning, potentially explaining its fewer failures than the smartphone, particularly in whiteboard wiping. In VR, rapid or unintended controller movements sometimes coincided with near-singular configurations, interrupting execution and requiring manual recovery. The leader arm’s limited degrees of freedom appeared to hinder fine positioning while maintaining end-effector orientation, particularly when aligning the vessel with the cup during tea pouring.

\textbf{Hypothesis Testing.} We analyzed the questionnaire results using one-sided exact paired
sign tests~\cite{dixon1946statistical}. The primary outcomes for
\textbf{H.1}, \textbf{H.2}, and \textbf{H.3} were ease of learning
(Q1), movement predictability (Q5), and post-task physical fatigue
(Q7), respectively. Ties were excluded from the corresponding sign
tests. Figure~\ref{fig:primary_user_study_ratings} summarizes the these outcomes.

\begin{itemize}
    \item \textbf{Ease of Learning (H1).}
    The PC interface received significantly higher ease-of-learning
ratings than both VR ($p < 0.05$) and the leader arm
($p < 0.05$). The smartphone interface also received significantly
higher ratings than VR ($p  < 0.01$) and the leader arm
($p < 0.01$). Participants found PC and smartphone control easy to learn, sometimes linking this to gaming experience. Smartphone controls were clearer, whereas PC use required to remember more keyboard operations. Some found VR motion mapping straightforward, but unintended hand movements made stable orientation control harder to learn. Difficulties with the
leader arm were associated with the different kinematic
structures of the leader and follower.

    \item \textbf{Interaction Predictability (H2).}
    The PC interface received significantly higher predictability
ratings than the leader arm ($p<0.05$), but not VR ($p=0.1133$).
The smartphone interface scored significantly higher than both
VR ($p<0.05$) and the leader arm ($p<0.01$). Participants reported that direct end-effector control in the
camera view helped them anticipate robot--environment interactions.
However, some PC users struggled to judge spatial relationships
from the elevated frontal viewpoint. This may partly explain
the nonsignificant PC--VR difference and highlights the importance
of camera viewpoints that clearly convey spatial relationships.

    \item \textbf{Physical Fatigue (H3).}
    Both interfaces were associated with significantly lower
self-reported physical fatigue than VR (PC: $p<0.05$;
smartphone: $p<0.001$) and the leader arm (both $p<0.01$),
supporting \textbf{H.3}. Participants linked VR fatigue to
repeated controller repositioning. With the tested leader
arm, they reported using both hands to reposition the arm
and adjust its joints. In contrast, mouse, keyboard, and
touchscreen control were described as less physically demanding.
\end{itemize}

\begin{figure}
    \centering
    \includegraphics[width=1\linewidth]{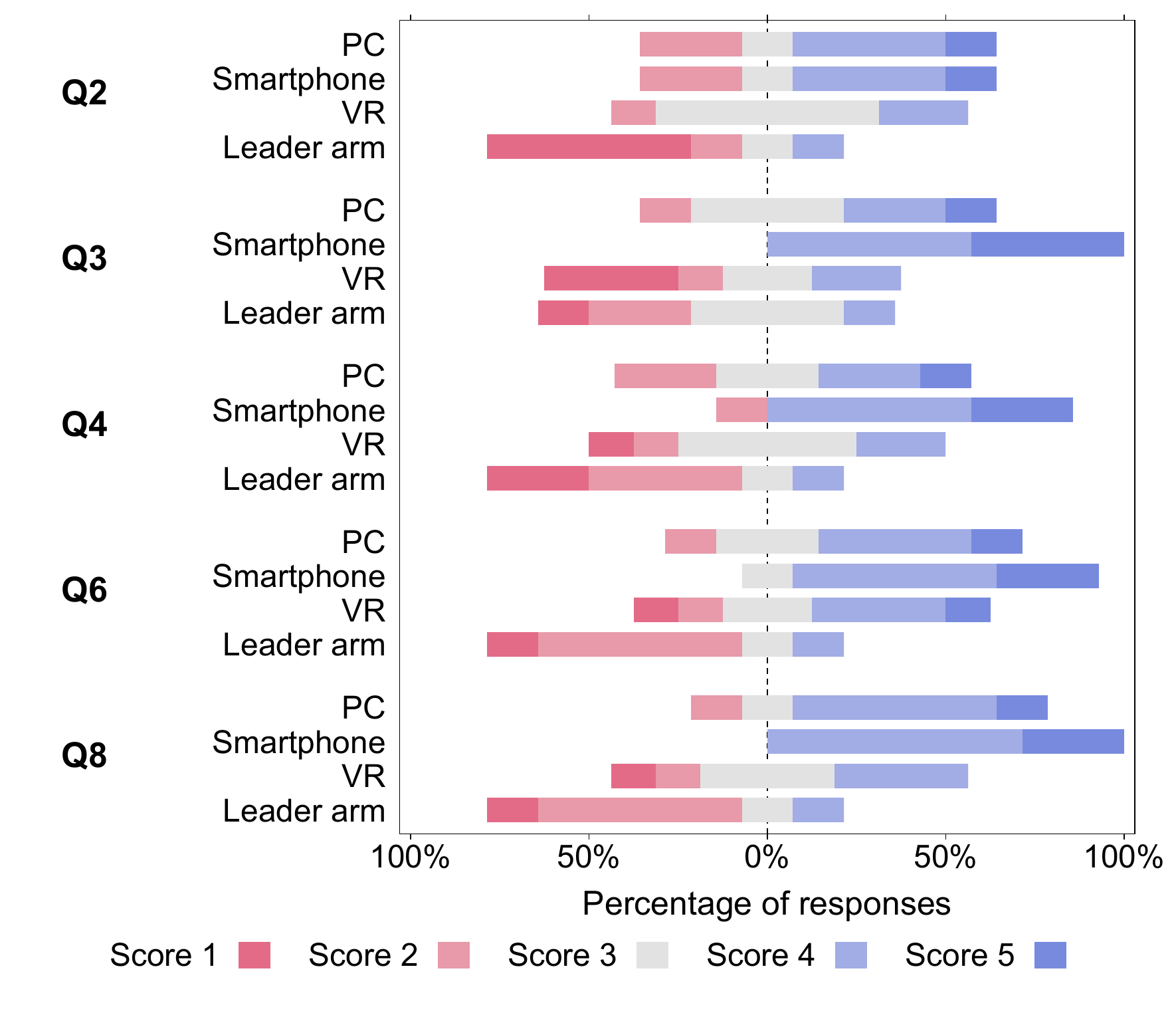}
    \caption{
        Diverging stacked bars show the percentage distributions
        of other results on questionnaire across the four
        teleoperation interfaces. Higher scores indicate more favorable evaluations.
    }
    \label{fig:secondary_questionnaire}
\end{figure}

\textbf{Secondary Questionnaire Results.}
Figure~\ref{fig:secondary_questionnaire} summarizes the rating
distributions for position control (Q2), orientation control
(Q3), input-to-motion naturalness (Q4), mental comfort (Q6),
and overall experience (Q8).

For position control, the PC and smartphone interfaces each
received ratings of 4 or 5 from 66.7\% of participants,
although the PC received a larger proportion of ratings of 5
(33.3\% vs 16.7\%). Participants reported that mouse
input allowed finer positional adjustments of the end
effector. In contrast, the smartphone interface received
the most favorable orientation-control ratings: all
participants assigned it a score of 4 or 5.
Participants described the smartphone's orientation-control
interface as more intuitive.

The smartphone interface also received the largest
proportions of ratings of 4 or 5 for input-to-motion
naturalness (91.7\%) and mental comfort (83.3\%).
Participants reported that the smartphone's on-screen
interaction corresponded more directly to changes in
end-effector pose.
The higher score is also caused by the clarity of the camera image.
These comments suggest that the close correspondence
between the visual interface and pose control, together
with clear camera feedback, may have contributed to the
higher mental-comfort ratings.

For overall experience, all participants rated the
smartphone interface 4 or 5. In conclusion,
both interfaces received favorable overall evaluations, with particularly positive ratings for the smartphone in orientation control, input-to-motion naturalness, and mental comfort.

\begin{figure}
    \centering
    \includegraphics[width=1\linewidth]{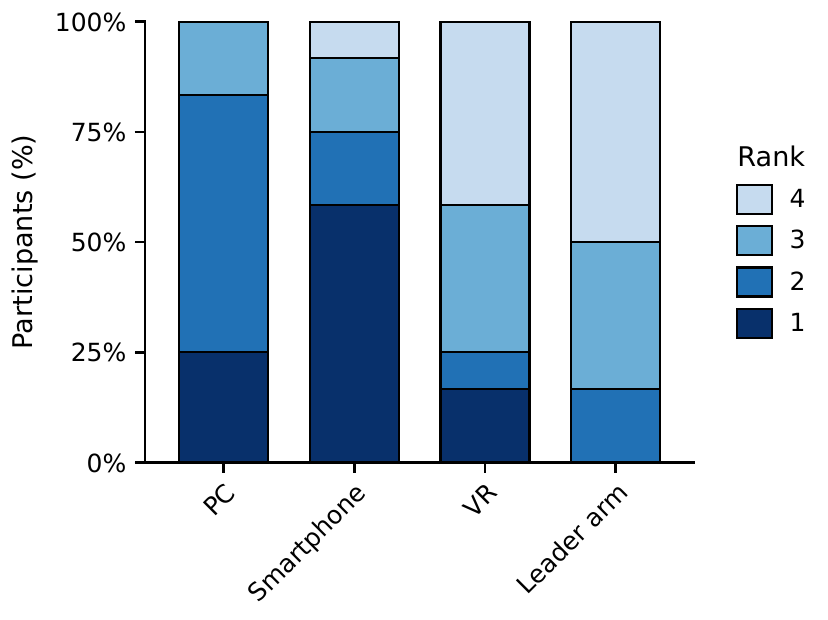}
    \caption{Overall interface preference rankings ($N=12$)
    after completing all four interfaces, with darker blue indicating
    higher preference.}
    \label{fig:overall_ranking}
\end{figure}

\begin{figure*}[t]
    \centering
    \includegraphics[
        width=0.95\textwidth,
        height=0.9\textheight,
        keepaspectratio
    ]{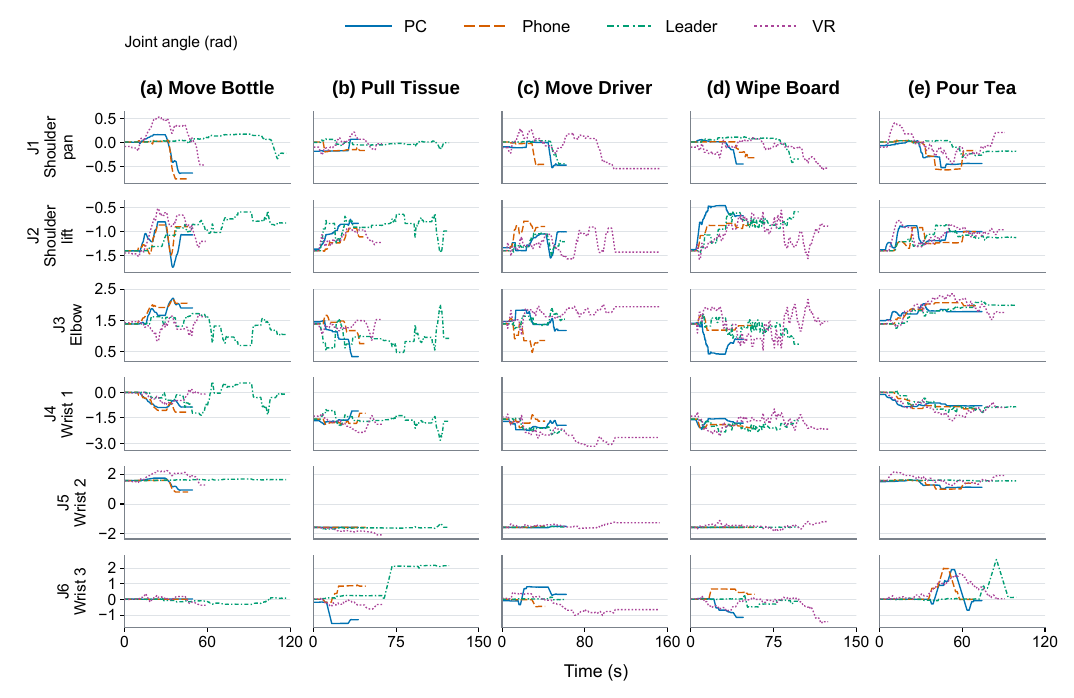}
    \caption{
        Comparison of robot joint-angle trajectories obtained using different
        teleoperation interfaces across five manipulation tasks.
    }
    \label{fig:joint_trajectory_comparison}
\end{figure*}

\textbf{Overall Device Preference.}
Overall interface preference rankings after participants completed all four interface conditions (\(N=12\)) is shown in Fig \ref{fig:overall_ranking}. Stacked bars show the percentage of participants assigning each rank, where 1 indicates the most preferred interface and 4 the least preferred. The smartphone interface received
the most first-place rankings, with 7 of 12 participants
(58.3\%) selecting it as their preferred interface.
The PC interface was ranked among the top two by 10 participants
(83.3\%) and was never ranked last.
Together, the PC and smartphone interfaces accounted for 10 of the 12 first-place
rankings, indicating that most participants preferred one of
our everyday-device interfaces under the evaluated conditions.

\textbf{Trajectory Analysis.}
We evaluate collected trajectory smoothness using whole-joint
dimensionless squared jerk ~\cite{HoganSternad2009Smoothness} to the robot's
six joints:
\begin{equation}
    J^{\mathrm{whole}}
    =
    \frac{T^{5}}{N\sum_{i=1}^{6} A_i^{2}}
    \int_{\mathcal{T}}
    \sum_{i=1}^{6}
    \left(
        \frac{\mathrm{d}^{3}q_i(t)}{\mathrm{d}t^{3}}
    \right)^{2}
    \,\mathrm{d}t,
    \label{eq:whole_joint_jerk}
\end{equation}

where $N$ is sample size per task per system, $q_i(t)$ is the angle of joint $i$, $T$ is their total duration, and
$A_i=\max_{t\in\mathcal{T}}q_i(t)-\min_{t\in\mathcal{T}}q_i(t)$
is the joint's angular range. Lower scores indicate greater
smoothness under this metric. Trajectories are linearly resampled to $50$~Hz.

\begin{table}[!t]
    \centering
    \caption{
        Whole-joint dimensionless squared jerk
        ($J^{\mathrm{whole}}/10^{12}$).
        Mean denotes the average across five tasks.
        The lowest value in each column is bold.
    }
    \label{tab:trajectory_jerk}
    \small
    \setlength{\tabcolsep}{2.2pt}
    \renewcommand{\arraystretch}{1.1}

    \resizebox{\columnwidth}{!}{%
        \begin{tabular}{@{}lrrrrrr@{}}
            \toprule
            \textbf{Interface} &
            \shortstack{\textbf{Move}\\\textbf{bottle}} &
            \shortstack{\textbf{Pull}\\\textbf{tissue}} &
            \shortstack{\textbf{Move}\\\textbf{driver}} &
            \shortstack{\textbf{Wipe}\\\textbf{board}} &
            \shortstack{\textbf{Pour}\\\textbf{tea}}  &
            \textbf{Mean} \\
            \midrule
            PC
            & \textbf{0.0729}
            & 0.8986
            & 18.8128
            & 4.4662
            & 16.0180
            & 8.0537 \\
            Smartphone
            & 0.3132
            & \textbf{0.4531}
            & 2.9228
            & \textbf{3.3697}
            & \textbf{2.3844}
            & \textbf{1.8887} \\
            VR
            & 0.5835
            & 0.5751
            & 89.9897
            & 155.8781
            & 11.2176
            & 51.6488 \\
            Leader arm
            & 45.8314
            & 44.7541
            & \textbf{2.8819}
            & 43.4595
            & 9.1176
            & 29.2089 \\
            \bottomrule
        \end{tabular}%
    }
\end{table}

As shown in Table~\ref{tab:trajectory_jerk}, trajectories
collected using PC and smartphone had lower mean dimensionless
squared jerk across the five tasks. It may be attributed to input filtering
and participants' familiarity with these daily devices. In contrast, VR's higher jerk may be linked to unintended hand
movements during mid-air controller use, as discussed earlier. Figure~\ref{fig:joint_trajectory_comparison} shows the six-joint trajectories
recorded from one participant across the five tasks.
In these examples, PC and smartphone have shorter recorded
durations than VR and the leader arm.
The VR trajectories also exhibit more frequent, irregular
joint-angle fluctuations, particularly in Tasks~3 and~4,
whereas PC and smartphone generally show more stable movements.

\section{DISCUSSIONS AND CONCLUSIONS}
In this work, we presented a view-aligned teleoperation framework that enables 6-DoF end-effector pose control using a standard mouse-and-keyboard interface or a smartphone. By combining direct interaction within the camera view with dedicated depth and orientation controls, the system allows users to specify robot motion without specialized teleoperation controllers. Pixel-space filtering and an interruptible trajectory buffer further support
smooth motion execution while allowing operators to revise ongoing motion when their intent changes.

Across five manipulation tasks, both interfaces required fewer retries than the tested VR and leader-arm configurations, with significantly higher ease-of-learning ratings and lower self-reported physical fatigue. The smartphone received significantly higher interaction-predictability ratings than both baselines, whereas the PC interface showed a significant advantage only over the leader arm. In addition, both interfaces produced lower mean whole-joint
dimensionless squared jerk, indicating smoother collected trajectories.

Nevertheless, the current interaction design has limitations. Although all dimensions of the 6D pose are controllable, coordinating simultaneous multi-axis translation or rotation remains challenging, and users may need to decompose coupled motions into sequential adjustments. The system also remains sensitive to camera placement and visual feedback, which affect users' perception of spatial relationships between the end effector and surrounding objects. In addition, reliable screen-to-robot mapping requires accurate camera--robot calibration to reliably translate screen-space inputs into robot motion. Future work will explore more flexible multi-axis interaction and reduced dependence on camera configuration.

\section*{APPENDIX}

\begin{table}[H]
    \centering
    \caption{Post-task questionnaire for evaluating the teleoperation interfaces.}
    \label{tab:questionnaire}

    \small
    \setlength{\tabcolsep}{4pt}
    \renewcommand{\arraystretch}{1.1}

    \begin{tabularx}{\columnwidth}{
        @{}l>{\raggedright\arraybackslash}X@{}
    }
        \toprule
        \textbf{No.} & \textbf{Question} \\
        \midrule

        Q1 & How would you rate the ease of learning to use
             this interface? \\
        \addlinespace[2pt]

        Q2 & How would you rate the ease of controlling
             the robot gripper's position? \\
        \addlinespace[2pt]

        Q3 & How would you rate the ease of controlling
             the robot gripper's orientation? \\
        \addlinespace[2pt]

        Q4 & The relationship between my inputs and
             the gripper's movements felt natural. \\
        \addlinespace[2pt]

        Q5 & I could predict how the robot would interact
             with the environment in response to my inputs. \\
        \addlinespace[2pt]

        Q6 & How would you rate your mental comfort
             while using this interface? \\
        \addlinespace[2pt]

        Q7 & How physically tired do you feel
             when using this interface? \\
        \addlinespace[2pt]

        Q8 & How would you rate your overall experience
             using this interface? \\

        \bottomrule
    \end{tabularx}
\end{table}


\end{document}